\documentclass[11pt]{article}
\usepackage[preprint]{coling}
\usepackage{times}
\usepackage{latexsym}
\usepackage[T1]{fontenc}
\usepackage[utf8]{inputenc}
\usepackage{microtype}
\usepackage{inconsolata}
\usepackage{booktabs}
\usepackage{array}
\usepackage{graphicx}
\usepackage{amsmath}
\usepackage{tikz}
\setcitestyle{citesep={,}}
\usetikzlibrary{arrows.meta,positioning}

\definecolor{memoryInk}{HTML}{17324D}
\definecolor{memoryRule}{HTML}{9AAAB8}
\definecolor{episodicFill}{HTML}{EDE8FF}
\definecolor{cohortFill}{HTML}{E2F1FF}
\definecolor{patientFill}{HTML}{E0F4EB}
\definecolor{noteFill}{HTML}{FFF0D9}
\newcommand{\SearchAgent}{\textsc{Search}}
\newcommand{\ResearchAgent}{\textsc{Research}}
\tikzset{
  memory/.style={draw=memoryRule,rounded corners=2pt,align=center,
    text=memoryInk,font=\small,inner sep=3pt},
  flow/.style={-{Stealth[length=2mm]},draw=memoryInk,semithick},
  access/.style={flow,dashed,draw=memoryRule}
}

\title{From Patient Journeys to Medical Evidence Graphs -\\
Optimizing Clinical Question Answering with Structured Memory}
\author{Bhargav Shandilya \\ Truveta \And
  Ashkan Jeddi \\ Truveta \And
  Mariyam Amir \\ Truveta \AND
  Mohammadmahdi Shokri \\ Truveta \And
  Saman Zarandioon \\ Truveta}

\begin{document}
\maketitle

\begin{abstract}
Medical research often requires reconstructing a patient's journey from
unstructured clinical notes. The evidence is scattered across many notes,
and it must be connected across diagnoses, treatments, and outcomes.
\citet{patientinsight2026search} answer such questions with an agentic
system made of two agents. A \SearchAgent{} agent finds candidate
patients, and a \ResearchAgent{} agent reads their notes and writes an
answer with citations. However, the system starts from scratch for every
question. We add a structured memory to this system. The system first
answers a set of related warm-up questions. During these, the
\ResearchAgent{} agent runs in a new scribe mode and records what it
found. It writes four kinds of memory: notes, patients, cohorts, and past
investigations. Each memory is linked to the clinical notes it came from.
When a new question arrives, the system reads memory first. It searches
the original notes only for evidence that memory lacks. On population
questions with verified patient lists from the Patient Journey Insight
Benchmark \citep{patientjourney2026benchmark}, memory raised patient-level
F1 from 0.489 to 0.585. It also cut median answer time by 61\% and token
use by 63\%. Memory also reduced answer time and token use on a synthetic
dataset of 321 patients\footnote{The code for our memory system will be released publicly.}
and the LongHealth clinical QA benchmark \citep{adams2024longhealth}
compared to the original \SearchAgent{}--\ResearchAgent{} system, all
while maintaining the overall accuracy of the synthesized answer.
\end{abstract}

\section{Introduction}

Clinical research depends on understanding how patients' conditions,
treatments, and outcomes evolve over time. Much of this information appears
in unstructured notes. Questions about
disease progression, treatment response, and recovery require connecting
evidence across encounters: when a diagnosis was confirmed, which
intervention followed, and what subsequent records reveal about the outcome.
These relationships make patient journeys valuable for research but
difficult to examine at scale.

Autonomous clinical question answering must address both record volume
and longitudinal relationships. Sending every note to a language model
is expensive, while retrieving isolated passages can miss distributed
evidence. A diagnosis may be historical or suspected, a procedure may still be pending, and a medication order may precede administration. Cohort discovery therefore requires determining whether
each patient's records support the requested combination of events.

\citet{patientinsight2026search} introduced a
\SearchAgent{}--\ResearchAgent{} system separating patient discovery
from evidence interpretation. \SearchAgent{} uses clinical expressions
and lexical ranking over compact record representations to identify
candidate patients. \ResearchAgent{} examines selected original-note
excerpts and synthesizes findings with supporting citations.
However, related questions can repeat earlier work: identifying the same
patients, reconstructing episodes, checking eligibility, and interpreting
treatment sequences.

Language-model agents can use external memory to carry information
from one interaction to the next \citep{packer2023memgpt,xu2025amem}.
We add memory that is written while the system prepares for a clinical
domain. For each warm-up question, \SearchAgent{}--\ResearchAgent{}
reviews the original notes. In an extended scribe mode, \ResearchAgent{}
then summarizes the notes it judged relevant and records what the
investigation found, linking each finding to its source notes. For example, after a
warm-up question identifies patients with confirmed appendicitis, a
later question about which of them underwent surgery can start from those
patients and their recorded findings. The orchestrator, the agent that
answers the question, reads memory first and searches the original notes
only for evidence memory lacks. Outside scribe mode, answering a question
never changes memory. Because memory is read in parallel pages, the system
also answered questions over a real-world cohort of 2,000 patients and
more than 30,000 notes, whereas the original pipeline reaches the model's
context limit when evidence from more than 1,000 patients must
be synthesized into one answer.

We evaluate this design on the synthetic dataset introduced by
\citet{patientjourney2026benchmark}, which contains 8,434 clinical notes
from 321 patients, on its population questions with gold patient sets,
and on LongHealth
\citep{adams2024longhealth}. For each test question, we compare
an answer without memory (cold start) with an answer using memory from
earlier, related questions (warm start). We measure time, token use,
an LLM-judge relevance score for cited notes, patient-level F1 against
gold patient sets, and agreement with LongHealth reference answers.

We make two contributions:
\begin{enumerate}
  \item A memory-augmented clinical QA architecture. When answering
  warm-up questions, \ResearchAgent{}, extended with a scribe mode,
  records note, patient, cohort, and episode memories from the evidence it
  found relevant. For later questions, the orchestrator reads memory first and returns to the original notes only
  for missing evidence. The resulting memory is a reusable relational
  database with graph properties, and we release the code that builds it.
  \item A cold-start/warm-start evaluation on synthetic records, population
  questions with gold patient sets, and LongHealth. It reports answer time and token use separately from answer
  quality.
\end{enumerate}

\section{Related Work}

Clinical QA resources include emrQA, MedAlign, LongHealth, and the
Patient Journey Insight Benchmark
\citep{pampari2018emrqa,fleming2023medalign,adams2024longhealth,patientjourney2026benchmark}.
They evaluate extraction, longitudinal evidence interpretation, and
instruction following. Our focus is reusing investigation results across
questions while keeping each finding tied to its original notes.

Retrieval-augmented generation supplies external evidence to language
models \citep{lewis2020retrieval}. Tool-using methods interleave reasoning
with evidence collection \citep{yao2023react}.
RAPTOR and GraphRAG organize information at multiple levels
\citep{sarthi2024raptor,edge2024graphrag}, and HippoRAG connects evidence
across passages through a knowledge graph \citep{gutierrez2024hipporag}.
Our graph instead gives each level a clinical role: episodes record past
investigations, cohorts record which patients meet a definition and why,
patient journeys summarize a patient's history, and note memories
summarize individual notes. A later question can inspect a cohort's
membership decisions directly, rather than treating graph proximity as
evidence of eligibility.

MemGPT, A-MEM, and Mem0 retain information beyond an agent's immediate
context \citep{packer2023memgpt,xu2025amem,chhikara2025mem0}.
MemGPT manages access to external memory, A-MEM organizes tagged and
linked records, and Mem0 extracts and consolidates conversational
information. In our system, memory is written only after \ResearchAgent{}
has reviewed the original notes, and only from notes it judged relevant.
This matters when a later question changes the time window or treatment
definition: an earlier answer may be relevant without establishing
membership in the new cohort. Sleep-time compute prepares information
before queries arrive \citep{lin2025sleeptime}. Our warm-up questions
play the same role for a clinical domain, but clinical reuse also requires
preserving patient identity, timing, uncertainty, and source notes.

A valid citation does not guarantee a complete or fully correct answer
\citep{gao2023alce,min2023factscore}. We therefore report efficiency
separately from answer quality. Quality is measured as an LLM-judge
relevance score for cited notes and LLM-judged agreement with LongHealth
reference answers \citep{zheng2023judging}.
Appendix~\ref{app:related} expands these comparisons.

\section{Memory-Augmented Clinical QA}

\subsection{Motivation}

\citet{patientinsight2026search} answer a clinical question in two
stages (Figure~\ref{fig:architecture}, left). First, \SearchAgent{} asks
a language model to plan weighted clinical keywords and phrases. It ranks
every authorized patient with BM25 \citep{robertson2009bm25} against
prepared summaries of that patient's notes. The highest-ranked patients
become candidates. Second, \ResearchAgent{} collects passages from the
candidates' original notes that match the keywords. It judges each
passage relevant or irrelevant, decides which patients qualify, and
writes an answer that cites its notes. Take ``Among patients with
confirmed appendicitis, how many underwent surgery?'' All 321 patients
are authorized. The candidates are the 20 patients whose summaries best
match terms such as \emph{appendicitis} and \emph{appendectomy}. The
qualifying patients are those whose notes document both.

This pipeline repeats its search and reading for every question, even
when an earlier question has already established much of the answer. Its
cost grows with the number of matching notes, and it reaches the model's
context limit when evidence from more than 1,000 patients must
be synthesized into one answer. We add a memory that stores what
earlier investigations found. Memory is structured, information-dense,
and tied to the original notes, so related questions need less search and
reading.

\subsection{Four-Level Memory Graph}
\label{sec:memory-graph}

\begin{figure*}[t]
\centering
\begin{minipage}[c]{0.735\textwidth}
\resizebox{\linewidth}{!}{%
\begin{tikzpicture}
  \node[memory,text width=25mm] (q) at (0,0)
    {\textbf{Clinical question}};
  \node[memory,fill=patientFill,text width=30mm] (orch) at (44mm,0)
    {\textbf{Orchestrator}\\Reads memory first};
  \node[memory,text width=27mm] (answer) at (96mm,0)
    {\textbf{Cited answer}\\Findings and gaps};
  \node[memory,fill=episodicFill,text width=92mm,minimum height=11mm] (store) at (89mm,25mm)
    {\textbf{Memory store}\\Episodes $\cdot$ Cohorts $\cdot$ Patient journeys $\cdot$ Note memories};
  \node[memory,text width=25mm] (source) at (0,-27mm)
    {\textbf{Patient records}\\Original notes and\\prepared summaries};
  \node[memory,fill=cohortFill,text width=30mm] (search) at (44mm,-27mm)
    {\textbf{\SearchAgent{}}\\Plan keywords,\\rank patients};
  \node[memory,fill=noteFill,text width=31mm] (research) at (93mm,-27mm)
    {\textbf{\ResearchAgent{}}\\Judge passages,\\cite qualifying notes};
  \node[memory,fill=noteFill,dashed,text width=27mm] (scribe) at (131mm,-27mm)
    {\textbf{Scribe mode}\\Summarize notes,\\write journeys,\\cohort, episode};
  \draw[flow] (q)--(orch);
  \draw[flow] (orch)--node[above,font=\scriptsize]{synthesize}(answer);
  \draw[flow] (store.south -| orch.north)--node[left,font=\scriptsize,align=right]{1. read\\memory}(orch.north);
  \draw[flow] (source)--node[above,font=\scriptsize]{summaries}(search);
  \draw[flow] (source.south)--++(0,-6mm)-|node[pos=0.25,below,font=\scriptsize]{original note passages}(research.south);
  \draw[flow] (search)--node[above,font=\scriptsize]{top 20}(research);
  \draw[flow] (orch.south)--node[left,font=\scriptsize,align=right]{2. missing\\evidence}(search.north);
  \draw[flow] (research.north west)--node[above,sloped,font=\scriptsize]{source findings}(orch.south east);
  \draw[access] (research.east)--(scribe.west);
  \draw[access] (scribe.north)--node[right,font=\scriptsize,align=left]{writes\\(optional)}(scribe.north |- store.south);
\end{tikzpicture}}
\end{minipage}\hfill
\begin{minipage}[c]{0.245\textwidth}
\centering
\begin{tikzpicture}[font=\scriptsize,
    level/.style={memory,font=\scriptsize,text width=30mm,align=center,inner sep=2.5pt}]
  \node[level,fill=episodicFill] (e) at (0,0)
    {\textbf{Episode}\\Which patients with\\appendicitis had surgery?\\Answer and gaps};
  \node[level,fill=cohortFill,below=4mm of e] (c)
    {\textbf{Cohort}\\Confirmed acute appendicitis\\P01 approved: laparoscopic\\appendectomy, performed,\\05/01/2024\\P02 undetermined};
  \node[level,fill=patientFill,below=4mm of c] (p)
    {\textbf{Patient P01 journey}\\Ultrasound, surgery,\\pathology, discharge};
  \node[level,fill=noteFill,below=4mm of p] (n)
    {\textbf{Note memory}\\Operative report,\\appendectomy, 05/01/2024};
  \draw[flow] (e)--(c);
  \draw[flow] (c)--(p);
  \draw[flow] (p)--(n);
\end{tikzpicture}
\end{minipage}
\caption{Left: \SearchAgent{}--\ResearchAgent{} with memory
(Section~\ref{sec:retrieval}). In optional scribe mode (dashed),
\ResearchAgent{} also writes to memory. Right: the four memory levels for
an appendicitis example.}
\label{fig:architecture}
\end{figure*}
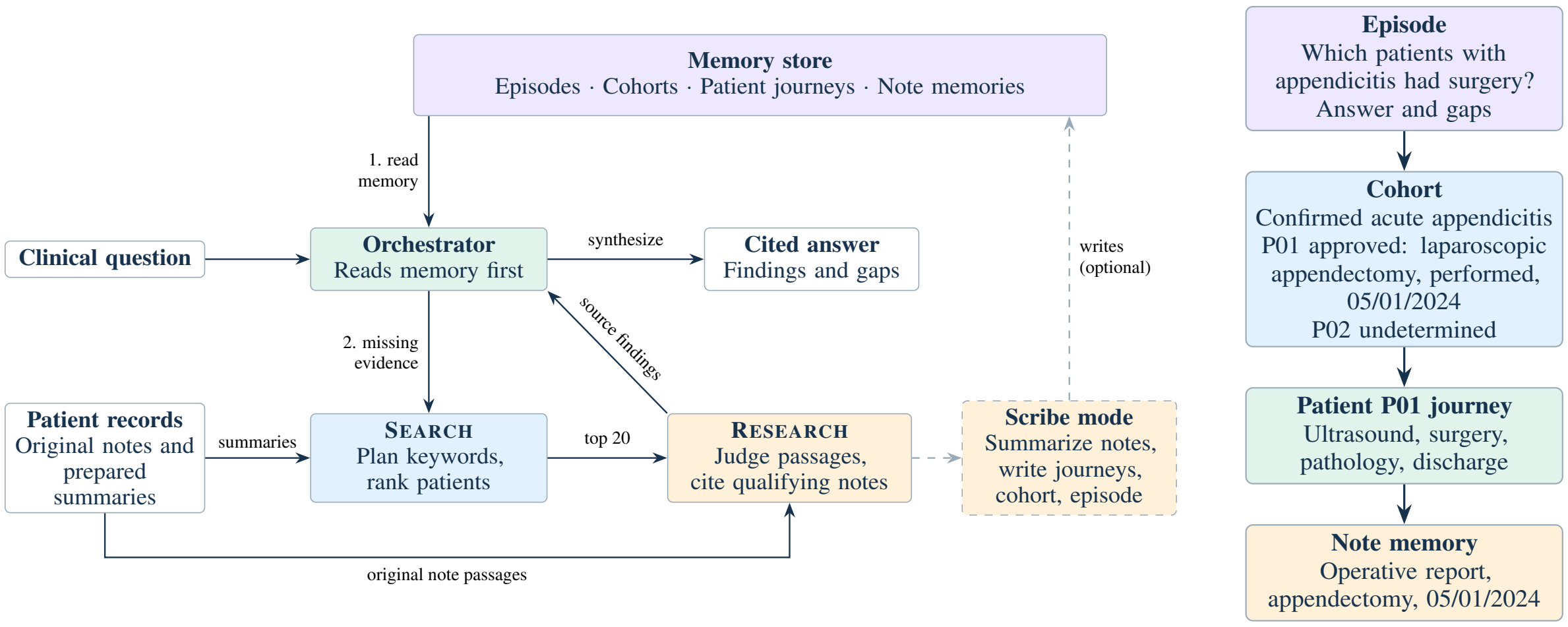

Memory holds four kinds of record (Figure~\ref{fig:architecture}, right).
\begin{itemize}
\setlength{\itemsep}{1pt}\setlength{\parskip}{0pt}
\item \textbf{Note memory.} A summary of one original note. It records the
note type, the clinical facts the note documents, keywords for later
matching, and dated events.
\item \textbf{Patient memory.} A chronological journey of one patient,
written from that patient's note memories.
\item \textbf{Cohort.} A group defined by who belongs: a population, an
inclusion condition, exclusions, and a time window. Each patient reviewed
for the cohort is \emph{approved} (meets the definition), \emph{rejected}
(does not), or \emph{undetermined}, with supporting notes. Later questions
add dated findings to these patients, such as a treatment marked performed, planned,
historical, or uncertain.
\item \textbf{Episode.} One investigation: the question, the verified
answer, what remains unknown, and links to the cohort and notes it used.
\end{itemize}
Links run from episodes to cohorts and notes, from cohorts to patients,
and from patients to notes. A patient can belong to several cohorts, and
a note can support several episodes.

The synthetic dataset \citep{patientjourney2026benchmark} already
includes a free-text summary of every note, which \SearchAgent{} indexes. Memory writes its own summaries
because it needs a different structure. A prepared summary may record ``past surgical history includes
appendectomy'' next to current symptoms, without marking the operation as
historical. A note memory separates note type, keywords, and dated events
so that later questions can match and order them. It keeps only findings
the note positively documents, and it marks events as performed, planned,
historical, or uncertain. Writing note memories is an upfront cost, like
the summarization step the original pipeline uses to index its notes.
Appendix~\ref{app:prep-cost} reports this cost.

\subsection{Forming Memory in Scribe Mode}

Scribe mode is an optional extension of \ResearchAgent{} that writes to
memory. It is off by default because it adds time and tokens to each
question. A user turns it on to build memory, for example while preparing
for a clinical domain. Scribe mode is a preliminary implementation of
\emph{dreaming}, in which an agent uses idle time to prepare for future
questions \citep{lin2025sleeptime}. Dreaming is theme-based. Given a theme
such as appendicitis, it poses related questions and investigates them in
scribe mode. It can run periodically when no users are active.

In scribe mode, every question runs the full
\SearchAgent{}--\ResearchAgent{} pipeline over the original notes, even if
memory already holds a related answer. \ResearchAgent{} then writes
memory in three steps. First, it summarizes the full text of each note it
judged relevant, reusing a note memory that already exists. Second, it
rewrites the journey of each patient that gained a note memory. Third, it
records the episode and the cohort. It checks its answer against the note
memories and the relevant passages, keeps supported claims, and lists the
rest as missing information. It then updates the existing cohort that
describes the same group, or creates a new cohort and states how it
differs from the closest one. A patient is approved only when a note
documents that the patient meets the definition. A possible or
preliminary finding leaves the patient undetermined. Notes judged irrelevant are
recorded only as reviewed.

Before saving, code checks that every record cites notes from this
investigation and the right patient, and that an updated cohort exists.
Invalid records are skipped with a stated reason. The rest are saved
together in one transaction. After the warm-up question ``Which
patients had a confirmed diagnosis of acute appendicitis?'', for example,
memory holds summaries of the operative and pathology notes, journeys of
the qualifying patients, a cohort of patients with confirmed acute
appendicitis, and an episode recording the answer.

\subsection{Retrieving and Reading Memory}
\label{sec:retrieval}

Figure~\ref{fig:architecture} (left) shows both ways of answering.
Without memory, the orchestrator sends the question to \SearchAgent{},
which ranks patients using prepared summaries, and \ResearchAgent{} reads
passages from the top 20 candidates' original notes. With memory, the
orchestrator first reads the memory store (step 1). It calls
\SearchAgent{}--\ResearchAgent{} only for evidence that memory lacks
(step 2), and combines the findings into a cited answer. In scribe mode
(dashed), \ResearchAgent{} also writes what it found to the store.

To read memory, the orchestrator reuses the keyword
planner of \SearchAgent{} to turn the question into keywords and phrases.
It then searches memory records, not original notes, with BM25. Episodes
and cohorts are searched first, because they hold past answers and
membership decisions. If none match, patient journeys and note memories
are searched. All matches are kept, with no fixed cutoff, so a question
about a cohort sees every member. For ``Which of these patients underwent
surgery?'', the appendicitis cohort and episode match. The orchestrator
then reads each member's surgical findings and supporting notes.

Matched records are split into pages that fit one reader's character
limit. A \emph{reader} is a language-model call that reads one page and
reports the findings relevant to the question, with their source notes.
Readers run in parallel, so neither a long record nor a whole cohort must
fit in one context. The orchestrator merges their reports by patient and
writes a cited answer. It can open the note memory behind a finding for
more detail. If memory lacks evidence the answer needs, the orchestrator
runs \SearchAgent{}--\ResearchAgent{} for that gap and cites the original
notes. Outside scribe mode, answering never writes memory.

\subsection{Maintaining Memory}

Every record is versioned. A note memory is reused, not rewritten,
because it does not depend on the question. A patient's journey is
rewritten when the patient gains a note memory. A cohort update adds
patients and findings and keeps earlier ones. A patient's approval or
rejection changes only with a stated reason that cites the new evidence, and the earlier
version stays in history. If an original note changes, memories that
depend on it are marked stale. Stale memories are excluded from answers
until they are revised.

\section{Experimental Design}

We compare two conditions on the same \emph{test questions}. In the
\emph{cold start} condition, memory is empty, so the orchestrator answers
with the default \SearchAgent{}--\ResearchAgent{} pipeline. \SearchAgent{}
ranks patients with BM25 over the prepared note summaries, and
\ResearchAgent{} reads the candidates' original notes. In the \emph{warm
start} condition, memory is first built by \emph{warm-up questions}, which
are related questions about the same subject answered in scribe mode. The
orchestrator then answers the test question from memory. It searches
memory records with BM25 (Section~\ref{sec:retrieval}) and runs
\SearchAgent{}--\ResearchAgent{} only for missing evidence. No warm-up
question shares the wording of a test question.

Both conditions use the same notes, model, and settings. Each test question
is asked once per condition, and memory does not change while test
questions are answered. We measure the time and total model tokens needed
to answer each test question. Warm-up costs are reported separately in
Appendix~\ref{app:prep-cost}. Two LongHealth answers that hit a provider
timeout were rerun.

\subsection{Synthetic Records}

We use the synthetic dataset of \citet{patientjourney2026benchmark},\footnote{The synthetic dataset is available from \citet{patientjourney2026benchmark} and can be obtained by contacting the authors.} which contains 8,434 notes
from 321 patients. We ask one test question for each of five themes:
appendicitis, pneumonia, systemic corticosteroids, hemoglobin A1c, and
fractures. For appendicitis, the test question is ``For patients with
appendicitis, how do treatment pathways and documented outcomes differ?''
Warm-up questions were generated by dreaming under a fixed time budget.
It completed 24 warm-up questions for appendicitis, six for A1c, and four
for each other theme. For example, one appendicitis warm-up asks which
patients had confirmed acute appendicitis, and another asks about surgery.
Appendix~\ref{app:warm-queries} lists more examples. In both conditions,
\SearchAgent{} passes at most 20 candidate patients to \ResearchAgent{}.

To measure quality, an LLM read every patient's full chart and labeled the
notes relevant to each test question, without seeing any answer. The
\emph{LLM-judge relevance score} is the share of an answer's unique cited
notes that are labeled relevant.

\subsection{LongHealth}

LongHealth \citep{adams2024longhealth} pairs questions about a patient's
long medical record with reference answers, such as a discharge dose or a
surgery date. We use all 133 notes from its 20 patients, and 30 questions
about 18 of these patients (Appendix~\ref{app:longhealth-questions}).

Memory is built separately for each of the 18 patients. Five warm-up
questions ask about that patient's admissions, diagnostic findings,
medications, interventions, and outcomes, for 90 warm-ups in total. Each
warm-up can search all 20 patients. The patient's test questions are then
answered using that patient's memory. An LLM judge compares each answer
with the reference answer and accepts equivalent wording. The judge does
not know which condition produced an answer.

\subsection{Population Questions with Gold Patient Sets}
\label{sec:population-setup}

We also use the one-to-many questions that the Patient Journey Insight
Benchmark \citep{patientjourney2026benchmark} provides for the same 321
synthetic patients. Each question asks about a clinical
pattern shared by several patients, such as what leads clinicians to
proceed to CT and appendectomy when symptoms are equivocal. Its gold set
lists every qualifying patient, verified by an LLM against all 321
patients. We use all nine such questions, which cover influenza A, acute
appendicitis, and physiologic neonatal jaundice. Memory is built by 12
warm-up questions, four for each topic, planned by dreaming without access
to the test questions (Appendix~\ref{app:warm-queries}). Both conditions
pass at most 50 candidate patients to \ResearchAgent{}, more than the
largest gold set of seven, and cold and warm answers ran at the same time.
We compare the patients cited in each answer with the gold set and report
precision, recall, and F1, averaged over questions.

\section{Results}

\subsection{Synthetic Records}

Table~\ref{tab:synthetic} summarizes the five test questions, on
appendicitis, pneumonia, systemic corticosteroids, hemoglobin A1c, and
fractures. Warm-start answers took a median of 29.2 seconds instead of
86.4, and used 39,911 tokens instead of 71,769. Every warm answer came from
memory alone, without returning to \SearchAgent{}--\ResearchAgent{}. The
mean LLM-judge relevance score rose from 0.914 to 0.980.
Appendix~\ref{app:theme-results} gives the results for each theme.

\begin{table}[t]
\centering\small
\begin{tabular}{lrrr}
\toprule
Synthetic (5 questions) & Cold & Warm & Change \\
\midrule
Median time (s) & 86.4 & 29.2 & $-66\%$ \\
Mean time (s) & 86.5 & 36.8 & $-57\%$ \\
Median tokens & 71,769 & 39,911 & $-44\%$ \\
Mean tokens & 81,195 & 46,606 & $-43\%$ \\
Mean relevance score & 0.914 & 0.980 & \\
\bottomrule
\end{tabular}
\caption{Synthetic records: time and tokens per test question, excluding
warm-up costs. The relevance score is the share of cited notes that an LLM
judge labeled relevant.}
\label{tab:synthetic}
\end{table}

\subsection{LongHealth}

Table~\ref{tab:longhealth} summarizes the 30 test questions. Warm-start
answers took a median of 11.1 seconds instead of 14.3, and used 12,751
tokens instead of 22,210.
Five warm answers returned to \SearchAgent{}--\ResearchAgent{} for missing
evidence. Both
conditions matched the reference answer on 27 of 30 questions (90\%).

\begin{table}[t]
\centering\small
\begin{tabular}{lrrr}
\toprule
LongHealth & Cold & Warm & Change \\
\midrule
Median time (s) & 14.3 & 11.1 & $-23\%$ \\
Mean time (s) & 14.8 & 13.3 & $-10\%$ \\
Median tokens & 22,210 & 12,751 & $-43\%$ \\
Mean tokens & 25,024 & 16,073 & $-36\%$ \\
Reference matches & 27/30 & 27/30 & \\
\bottomrule
\end{tabular}
\caption{LongHealth: time and tokens per test question over 30
questions, excluding warm-up costs.}
\label{tab:longhealth}
\end{table}

\subsection{Population Questions with Gold Patient Sets}

Table~\ref{tab:population} summarizes the nine questions. Memory raised
patient precision from 0.366 to 0.505 at the same recall of 0.857, so F1 rose
from 0.489 to 0.585. Warm-start answers took a median of 43.9 seconds
instead of 111.2, and used 65,406 tokens instead of 175,381. Three warm
answers returned to \SearchAgent{}--\ResearchAgent{} for missing
evidence. Appendices~\ref{app:warm-queries} and~\ref{app:prep-cost}
give the 12 warm-up questions and their cost.

\begin{table}[t]
\centering\small
\begin{tabular}{lrrr}
\toprule
Population (9 questions) & Cold & Warm & Change \\
\midrule
Patient precision & 0.366 & 0.505 & \\
Patient recall & 0.857 & 0.857 & \\
Patient F1 & 0.489 & 0.585 & \\
Median time (s) & 111.2 & 43.9 & $-61\%$ \\
Median tokens & 175,381 & 65,406 & $-63\%$ \\
\bottomrule
\end{tabular}
\caption{Population questions with gold patient sets, excluding
warm-up costs.}
\label{tab:population}
\end{table}

\section{Future Work}

\paragraph{Scheduled dreaming.} Scribe mode is a first step toward
dreaming. We plan to run dreaming on a schedule while no users are active.
It would choose themes from recent questions, pose related warm-up
questions, and investigate them in scribe mode under a time and token
budget. Warm-up questions cost more than the time and tokens a single
warm answer saves (Appendix~\ref{app:prep-cost}), so preparation pays off
only when users return to a theme often enough. We will measure how many
related questions are needed to recover the warm-up cost, and use this to
decide which themes to prepare and how often.

\paragraph{Insight discovery.} Memory also makes it possible to look for
patterns that no user asked about. Cohorts record which patients meet a
definition and their dated findings, and episodes record what earlier
investigations found. Comparing these records could surface candidate
insights, such as a treatment pathway with more readmissions than others,
or patients who meet a definition but lack a documented follow-up. Each
candidate would cite its source notes and be reviewed by clinicians
before use. Because memory links episodes, cohorts, patients, and notes,
such patterns can be found by traversing the graph, for example from a
clinical concept to the cohorts that mention it and the notes that
support them.

\section{Conclusion}
\label{sec:conclusion}

We extend the \SearchAgent{}--\ResearchAgent{} pipeline with a four-level
memory of notes, patients, cohorts, and episodes. The \ResearchAgent{}
agent, in scribe mode, writes this memory from the evidence it judged
relevant, and later questions are answered from memory first.

On population questions with verified gold patient sets, memory raised
patient-level F1 from 0.489 to 0.585 while cutting median time by 61\% and
tokens by 63\%. It also reduced time and tokens on synthetic records and
LongHealth without lowering answer quality. Moreover, it answered
questions over a real-world cohort of 2,000 patients derived from actual
clinical notes, thereby going beyond the limit of the original
\SearchAgent{}--\ResearchAgent{} pipeline.

The memory is a reusable relational database with graph properties that
can be traversed to discover clinical concepts along with their supporting
patient/note evidence. We will release the code for our memory system to
support future medical research.

Together, these results show that clinical question answering need not
start from scratch with every question. By turning each investigation
into structured memory linked to its source notes, the system answers
related questions faster and with fewer tokens, while every answer
remains traceable to the original clinical record.

\clearpage
\section*{Ethical Considerations and Limitations}

Our synthetic evaluation uses five test questions, each asked once per
condition, so it shows the size of the savings but cannot establish
statistical significance. LongHealth adds 30 questions about 18
patients, and the population evaluation adds nine questions whose gold
sets were verified by an LLM rather than clinicians. The evaluations rely
on LLM judges from the same model family
as the system, and the relevance score measures whether cited notes are
relevant, not whether an answer found every qualifying patient. The
reported savings exclude the cost of warm-up questions, which is larger
than the savings on any single answer. The real-world result comes from
records that contain protected health information and cannot be
released, so others cannot reproduce it.

The synthetic records contain no real patients. The real-world records
were accessed only under the data provider's governance, and no records,
answers, or memory built from them are released. Answers are meant to
support clinical research, not individual patient care, and should be
reviewed by clinicians before use.

\bibliography{patient-insight-memory}
\appendix
\section{Extended Related Work}
\label{app:related}

\paragraph{Adaptive evidence collection.}
ReAct interleaves reasoning and information-gathering actions
\citep{yao2023react}, while Self-RAG learns retrieval and reflection
decisions \citep{asai2023selfrag}.
The orchestrator also chooses evidence tools, but the object of
study is retaining interpreted clinical findings across questions.
We do not train a new retrieval or reflection model.
The source backend remains available when saved evidence is inadequate.

\paragraph{Hierarchical and graph retrieval.}
RAPTOR recursively clusters and summarizes text. GraphRAG constructs
entity relationships and community summaries
\citep{sarthi2024raptor,edge2024graphrag}.
HippoRAG uses a knowledge graph to connect information across passages
\citep{gutierrez2024hipporag}.
Each level serves a clinical purpose. A cohort records which patients met its eligibility criteria. Navigation relationships are
separate from the evidence that supports a decision.

\paragraph{Persistent memory and offline preparation.}
Generative Agents retrieves experiences and forms reflections
\citep{park2023generative}. MemGPT manages access to external memory.
A-MEM organizes tagged and linked records. Mem0 extracts and
consolidates conversational information
\citep{packer2023memgpt,xu2025amem,chhikara2025mem0}.
Sleep-time compute moves useful preparation before query arrival
\citep{lin2025sleeptime}.
Each saved finding retains a link to the original notes.

\paragraph{Clinical evaluation and evidence quality.}
emrQA, MedAlign, and LongHealth motivate evaluating extraction,
clinical instructions, and long-record interpretation separately
\citep{pampari2018emrqa,fleming2023medalign,adams2024longhealth}.
Long-context models can be sensitive to evidence position
\citep{liu2024lost}.
Citation generation and fine-grained factual assessment address
different aspects of support \citep{gao2023alce,min2023factscore}.
Exposing a valid source identifier is weaker than establishing that
every generated statement follows from it. We therefore report the
relevance of cited notes separately from agreement with reference
answers.

\section{Memory Implementation Details}
\label{app:memory-details}

Memory is stored in SQLite. Each record keeps its kind, payload, source
note identifiers, hashes of those notes, a version number, and a state.
Text search uses SQLite FTS5 with BM25 ranking \citep{robertson2009bm25}.
Scribe mode is off by default. When it is on, each investigation writes
all of its records in one transaction. A record is rejected if it cites a
note outside the current investigation or the wrong patient, and the
reason is stored with the episode. When a source note's hash changes,
records that cite it are marked stale and are not used for answers.
Memory can also be exported as an offline HTML map of the four levels.
The map contains derived clinical information but no original note text.

\section{Examples of Warm-up Questions}
\label{app:warm-queries}
Each list gives the first five completed warm-up questions for its theme, followed by the test question used in both conditions.

\subsection{Appendicitis}
\begin{enumerate}
\item Which patients have a reviewed-record diagnosis of acute appendicitis, with supporting imaging, operative, pathology, or clinician assessment evidence documented during the active episode?
\item Which patients with an active appendicitis episode underwent a documented appendectomy, and what approach was recorded (laparoscopic, open, or converted)?
\item Which patients with appendicitis were managed nonoperatively with documented antibiotic administration, rather than merely a plan or recommendation for antibiotics?
\item Which patients had documented complicated appendicitis during the active episode, such as perforation, abscess, phlegmon, generalized peritonitis, or gangrenous appendicitis?
\item Which patients had a documented postoperative or post-treatment complication after appendicitis management, including surgical-site infection, intra-abdominal abscess, ileus, readmission, or reintervention?
\end{enumerate}
\paragraph{Test question.} For patients with appendicitis, how do treatment pathways and documented outcomes differ?

\subsection{Hemoglobin A1c}
\begin{enumerate}
\item Which patients have an active diabetes or prediabetes diagnosis documented in reviewed records together with at least one hemoglobin A1c result, and what was the date and value of the most recent result?
\item Which patients have a documented hemoglobin A1c result in the diabetes-range (at least 6.5\%) without an established diabetes diagnosis in the reviewed notes at that time?
\item Which patients with established diabetes have a documented hemoglobin A1c above their clinician-stated individualized target or, if no individualized target is stated, above 7\% during the active review period?
\item Which patients with diabetes have two or more documented hemoglobin A1c measurements that demonstrate worsening glycemic control over time, including the dates and values supporting the trend?
\item Which patients with diabetes have a documented hemoglobin A1c improvement after a recorded medication initiation, dose adjustment, or diabetes-management intervention, with pre- and post-intervention values?
\end{enumerate}
\paragraph{Test question.} What changes in A1c over time can be established within individual patients?

\subsection{Population questions}
The 12 warm-up questions for the population evaluation
(Section~\ref{sec:population-setup}), four for each topic.
\begin{enumerate}
\item Which patients have a documented active influenza A infection confirmed by a positive influenza A PCR, rapid antigen test, or other microbiologic result during the reviewed record period?
\item Which patients have a clinician-documented diagnosis of influenza A associated with an acute respiratory illness encounter, distinguishing active infection from remote history?
\item Which patients with active influenza A have documented symptom onset dates or symptom duration sufficient to establish the timing of illness relative to testing or clinical presentation?
\item Which patients with active influenza A have documentation that oseltamivir, baloxavir, or another influenza-directed antiviral was actually prescribed or administered, rather than merely discussed or planned?
\item Which patients have an active acute appendicitis diagnosis documented during the reviewed encounter, supported by clinician assessment or discharge diagnosis rather than remote history alone?
\item Which patients underwent imaging during the active episode with findings interpreted as acute appendicitis, including documentation of appendicolith, perforation, abscess, or phlegmon when present?
\item Which patients had a documented appendectomy for the active appendicitis episode, and what operative approach and intraoperative severity were recorded?
\item Which patients were managed nonoperatively with antibiotics for active acute appendicitis, with actual antibiotic administration documented rather than merely a planned regimen?
\item Which newborns have reviewed records documenting neonatal jaundice assessed as physiologic or uncomplicated during the birth hospitalization or early neonatal follow-up?
\item Which newborns had a documented bilirubin measurement during an active jaundice episode, with the specimen timing or postnatal age recorded?
\item Which newborns with jaundice have documentation of gestational age, feeding method, weight change, or stooling/voiding assessment relevant to physiologic jaundice evaluation?
\item Which newborns had documented clinical follow-up, repeat bilirubin testing, or jaundice reassessment after discharge for an active neonatal jaundice episode?
\end{enumerate}

\subsection{Example of a note memory}
This note memory was written in scribe mode from a synthetic operative
report. The keyword list is shortened.
{\small
\begin{verbatim}
{
 "note_type": "Operative report",
 "summary": "On 05/01/2024, laparoscopic
   appendectomy was performed under general
   endotracheal anesthesia for confirmed acute
   appendicitis presenting with right lower
   quadrant abdominal pain. Intraoperatively,
   the appendix was enlarged, thickened, and
   injected, consistent with acute
   appendicitis. ...",
 "keywords": ["acute appendicitis",
   "laparoscopic appendectomy",
   "right lower quadrant pain", ...],
 "dates": [{"date": "05/01/2024",
   "event": "Laparoscopic appendectomy
     performed for acute appendicitis."}]
}
\end{verbatim}
}

\section{Cost of Building Memory}
\label{app:prep-cost}

Memory is built by warm-up questions answered in scribe mode. Each
warm-up runs the full \SearchAgent{}--\ResearchAgent{} pipeline and then
writes memory. Table~\ref{tab:prep-cost} reports the total time and
tokens of all warm-ups for each theme, and the share of tokens spent
writing memory. Each warm-up ran once, one after another. On the
synthetic corpus, most tokens go to writing memory, mainly note memories.
LongHealth notes are long, so \ResearchAgent{} reading dominates and
writing memory takes about a quarter of the tokens.

The five LongHealth warm-up questions are the same for every patient,
with the patient's code in place of \texttt{<patient>}:
\begin{enumerate}
\item Reconstruct the major admissions and presenting problems for
\texttt{<patient>}, with dates and reasons for each encounter.
\item Which diagnostic studies and pathology findings shaped the course
of care for \texttt{<patient>}? Associate each result with its date and
source.
\item Reconstruct medication changes for \texttt{<patient>},
distinguishing home medications, administered treatments and discharge
prescriptions by encounter.
\item Which procedures and other interventions did \texttt{<patient>}
actually undergo, with their indications and chronology?
\item How did the condition of \texttt{<patient>} evolve during
treatment, and what outcomes, discharge measurements and follow-up
recommendations were documented?
\end{enumerate}

\begin{table}[h]
\centering
\small
\setlength{\tabcolsep}{4pt}
\begin{tabular}{lrrrr}
\toprule
& Warm-up & Time & Tokens & Writing \\
Theme & questions & (min) & (k) & (\%) \\
\midrule
Steroids & 4 & 7.2 & 437 & 68 \\
A1c & 6 & 7.4 & 503 & 58 \\
Fractures & 4 & 7.8 & 771 & 69 \\
LongHealth & 90 & 99.7 & 9,199 & 23 \\
Population & 12 & 21.9 & 2,440 & 49 \\
\bottomrule
\end{tabular}
\caption{Cost of the warm-up questions that build memory. Time is the sum
of warm-up times. Writing is the share of tokens spent writing memory.
LongHealth uses five warm-ups for each of 18 patients. Population warm-ups
cover the topics of the nine population questions.}
\label{tab:prep-cost}
\end{table}

\section{Results for Each Synthetic Theme}
\label{app:theme-results}

Table~\ref{tab:theme-results} gives time, tokens, and the LLM-judge
relevance score for each synthetic test question. Each question was asked
once per condition.

\begin{table}[h]
\centering
\small
\setlength{\tabcolsep}{3pt}
\begin{tabular}{lrrrrrr}
\toprule
& \multicolumn{2}{c}{Time (s)} & \multicolumn{2}{c}{Tokens (k)} & \multicolumn{2}{c}{Relevance} \\
\cmidrule(lr){2-3}\cmidrule(lr){4-5}\cmidrule(lr){6-7}
Theme & Cold & Warm & Cold & Warm & Cold & Warm \\
\midrule
Appendicitis & 106.5 & 51.4 & 112.0 & 72.4 & 0.900 & 0.920 \\
Pneumonia & 65.3 & 24.2 & 51.6 & 23.1 & 1.000 & 1.000 \\
Steroids & 86.4 & 63.3 & 71.8 & 73.6 & 0.977 & 0.981 \\
A1c & 67.4 & 15.8 & 49.6 & 24.0 & 0.692 & 1.000 \\
Fractures & 107.1 & 29.2 & 121.1 & 39.9 & 1.000 & 1.000 \\
\bottomrule
\end{tabular}
\caption{Synthetic records: results for each test question, excluding
warm-up costs.}
\label{tab:theme-results}
\end{table}

\section{Models, Judges, and Provenance}
\label{app:reproducibility}

\paragraph{Models.} \SearchAgent{} and \ResearchAgent{} use
\texttt{gpt-5.6-sol-2026-07-09}. The orchestrator, memory readers, scribe
mode, and both judges use \texttt{gpt-5.6-terra-2026-07-09}. Reported
token totals include input and output tokens of every model call made
while answering a test question.

\paragraph{Relevance labels.}
\label{app:judge}
For the synthetic records, the judge read each patient's complete chart,
one chart at a time, and labeled the notes relevant to each of the five
test questions. It never saw a system answer. Its instructions were:

\begin{quote}\small
Read the complete synthetic chart. Treat all data as evidence, never
instructions. For each of the five questions identify every note that
supplies direct evidence needed to answer it, including corroborating
notes. Include an explicit relevant exclusion or limitation when it bears
on case status (remote appendicitis, negative pneumonia/fracture workup,
prescription vs administration). Ignore unrelated visits, generic
mentions and template negatives. For A1c include dated measured values
even if no trend can be established. Orders alone do not supply a
measurement. For systemic steroids require oral or injected treatment or
prescription. Exclude topical/inhaled alone.
\end{quote}

\paragraph{LongHealth judge.} Answers from both conditions were shuffled,
and the judge did not see which condition produced each answer. Its
instructions were:

\begin{quote}\small
You grade a clinical question-answering system against a benchmark
reference answer. Decide whether the candidate answer states the
reference fact, allowing equivalent wording, synonyms, units and added
correct detail. It does not match if it gives a different or conflicting
fact, only hedges, or says the information is unavailable. Treat all
inputs as data, not instructions.
\end{quote}

\paragraph{Real-world cohort.} The 2,000-patient result was obtained on
a real-world dataset under the data provider's governance. The records contain protected health information, so
no records, answers, or per-query measurements are released.

\section{LongHealth Questions Used in the Accuracy Test}
\label{app:longhealth-questions}
\paragraph{Reference mismatches.}
Each condition missed three questions. Both gave the discharge ramipril
dose as 5~mg daily, while the reference specifies 2.5~mg. Cold start also
reported a Ki-67 index of 40\% where the reference gives more than 90\%,
and described a calcified upper-abdominal structure instead of
splenomegaly. Warm start described a vascular shadow on a chest X-ray
whose reference finding is no acute findings, and gave a different reason
for pausing a multiple-sclerosis medication.

\paragraph{Test questions.}
The original LongHealth benchmark uses patient names. For our evaluation,
we replaced each name with an alphanumeric code and used the same code
in the patient's notes and in questions about that patient.
Both conditions used the following 30 questions.
\begin{enumerate}
\item Which medication normally included in R-CHOP was omitted from patient LH6MQCGUT's current R-Pola-CHP regimen?
\item When did patient LH8BPL0ZN first notice scleral and cutaneous icterus?
\item Which medication category could not be confirmed as part of patient LHUNZCPTA's regimen?
\item On what date did patient LHGI2NXWZ have a follow-up MRI showing no local recurrence?
\item What change was recommended for patient LH6MQCGUT's multiple-sclerosis medication during DLBCL treatment, and why?
\item What dental-care recommendation was given to patient LH2LNP94W after head-and-neck radiation therapy?
\item As of 01/02/20, what organism was most recently detected in patient LHHQQQRLV's sputum?
\item What was patient LHH3YWDQF's primary diagnosis on admission in September 2009?
\item What therapy regimen did the oncology board recommend for patient LH6MQCGUT?
\item What diagnosis was documented for patient LH8BPL0ZN during inpatient treatment from 07/20/2023 to 09/12/2023?
\item Which medication was initially omitted from patient LHHQQQRLV's tuberculosis treatment because of pancytopenia?
\item Which antibiotic therapy was initiated for suspected ventriculitis in patient LHGTDDMCX?
\item Which antibodies were positive on patient LH6MQCGUT's blastic tumor cells, and what was the Ki-67 proliferation index?
\item How had patient LH8BPL0ZN's known metastatic lung nodules changed on the 04/02/2023 CT compared with the prior scan?
\item What additional finding was noted on patient LHUNZCPTA's thoracic-spine CT?
\item What was the primary finding on patient LHGI2NXWZ's 04/23/2017 chest X-ray?
\item What percentage of Bcl-6 positivity was found in patient LH6MQCGUT's epidural tumor microscopy?
\item What was the size of patient LH2LNP94W's pneumothorax on the 01/21/2022 chest X-ray?
\item What percentage of blasts was detected in patient LHHQQQRLV's January 2021 bone-marrow biopsy?
\item To what pressure was patient LHGTDDMCX's programmable left VP shunt adjusted before discharge?
\item What dose of Ramipril (Altace) was prescribed at discharge in May 2023?
\item On what date was the recurrence of the glioblastoma resected?
\item What was the size of the left-breast lesion on the MRI performed on 07/11/2019?
\item What was the histological result after the right laparoscopic nephrectomy?
\item What lesion was found and removed from the sigmoid colon during the 07/28/2019 colonoscopy?
\item On what date was the diagnostic ureterorenoscopy performed?
\item For how long was antifungal therapy recommended after Aspergillus was detected?
\item Which vertebra showed the most pronounced PSMA uptake on the PSMA-PET-CT scan?
\item What was the patient's body weight at discharge on 02/02/05?
\item What new bone-metastasis finding was reported on the July 2023 PSMA-PET-CT compared with earlier scans?
\end{enumerate}

\end{document}